\documentclass[10pt,twocolumn,letterpaper]{article}

\usepackage[pagenumbers]{wacv}

\usepackage{tabularx,array,float}

\definecolor{wacvblue}{rgb}{0.21,0.49,0.74}
\usepackage[breaklinks,colorlinks,allcolors=wacvblue]{hyperref}
\hypersetup{
    pdftitle={Efficient Exact-Product Grocery Retrieval with Catalog-Preserving Query Adaptation},
    pdfauthor={Snehal Singh Tomar, Ali Maleky, Pradeep Karuturi, Shishir Kumar Prasad}
}

\title{Efficient Exact-Product Grocery Retrieval with Catalog-Preserving Query Adaptation}

\author{%
\begin{minipage}{0.975\textwidth}\centering
{\normalsize Snehal Singh Tomar\textsuperscript{1,$\dagger$},\; Ali Maleky\textsuperscript{2},\; Pradeep Karuturi\textsuperscript{2},\; Shishir Kumar Prasad\textsuperscript{2}}\\[4pt]
{\small \textsuperscript{1}Stony Brook University \qquad \textsuperscript{2}Instacart}\\[3pt]
{\scriptsize\ttfamily stomar@cs.stonybrook.edu, \{ali.maleky,pradeep.karuturi,shishir.prasad\}@instacart.com}
\end{minipage}}

\begin{document}
\maketitle
\begingroup\renewcommand{\thefootnote}{\fnsymbol{footnote}}\footnotetext[2]{Work done during an internship at Instacart.}\endgroup
\begin{abstract}
During online grocery fulfillment, in-store shoppers often need to identify the exact product requested by a customer, even when barcodes are unavailable or inconvenient to scan. Image-to-image retrieval offers a visual alternative by encoding shopper photographs and catalog images into a shared feature space, typically using large-scale pretrained vision encoders. Grocery retrieval, however, is naturally asymmetric. Catalog images are standardized, while shopper photographs vary in viewpoint, lighting, clutter, and occlusion. Jointly updating both encoders can also require regenerating a large catalog index. Frequent changes in inventories and visual models make such maintenance particularly relevant to retail systems. We therefore first select a strong pretrained visual encoder and then adapt the shopper-query pathway while preserving the catalog representation. Query-to-catalog contrastive learning and catalog-space hard negatives improve fine-grained matching without changing stored catalog vectors. On 6,172 unseen-product shopper queries against 138,188 catalog entries, our image-only retriever achieves $85.64\%$ top-one recall (R@1) on a reported $29.94$-millisecond (ms) retrieval path. A native 1024-dimensional trainable-catalog control yields $85.64\%$ R@1, compared with $85.50\%$ for a retrained frozen-catalog replica on the same recovered gallery. The difference is not statistically significant ($p=0.75$). Catalog preservation consequently avoids a full embedding refresh when only the query model changes. Optional vision-language semantic refinement increases R@1 to $90.5\%$, at approximately $2.68$ seconds per query in network-served measurements.
\end{abstract}
\begin{figure}[!t]
    \centering
    \includegraphics[width=\linewidth]{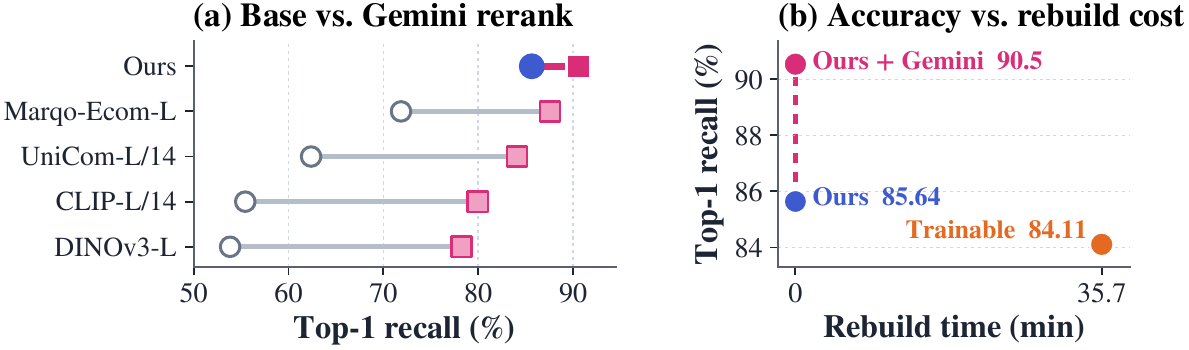}
    \caption{Accuracy and catalog-update cost. (a) Image-only retrieval and optional Gemini reranking. (b) The earlier 256-dimensional trainable-catalog control reaches 84.11\% top-one recall (R@1) with a 35.7-minute rebuild. Unlike the native 1024-dimensional control in Sec.~\ref{subsec:ablations}, the comparison also changes embedding size.}
    \label{fig:teaser}
\end{figure}
\section{Introduction}
\label{sec:intro}

Online grocery platforms increasingly rely on the same visual retrieval problem across several in-store workflows, mapping a noisy shopper photograph of a product to its exact product ID (PID) in the online catalog. During fulfillment, a shopper may need to verify the exact requested product or identify the correct replacement when it is unavailable. The same exact-PID resolution can also support in-store product discovery by linking a photographed item to granular nutrition, allergen, or health information. Exact matching is harder than category recognition, since packages can share brand, color, and layout while differing only in size, flavor, or formulation, while shopper photographs depart sharply from catalog hero images in viewpoint, illumination, occlusion, clutter, and scale. Our shopper imagery comes from a large retail platform with approximately 13 million catalog products. The platform scale motivates catalog reuse, although the experiments use explicitly scoped catalogs. Catalogs and retrieval models evolve independently, motivating accurate retrieval without repeated catalog-wide recomputation.

Figure~\ref{fig:teaser} shows image-only and vision-language model (VLM) refinement alongside the maintenance cost of an earlier dimension-unmatched control. The native-dimension comparison appears in Sec.~\ref{subsec:ablations}.

  Many image-to-image retrieval systems embed queries and candidates in a shared space and jointly adapt both sides through contrastive learning. Joint adaptation leaves both representation domains movable, even though grocery retrieval is strongly asymmetric. Catalog hero images are standardized and comparatively clean, whereas shopper photographs carry most of the domain shift. Updating the catalog encoder consequently moves an already useful target representation and invalidates the embeddings stored in the retrieval index, creating the catalog-migration problem studied more broadly in compatible retrieval~\cite{shen2020bct,pan2023boundary,seo2025backfilling}. When an update changes the catalog representation, regenerating the stored embeddings and updating the index adds a catalog-wide maintenance operation to the release process. We therefore impose catalog preservation as a design constraint and seek lightweight adaptation on the query side.

The asymmetry motivates a two-stage design. We first compare pretrained retrieval foundations to identify a suitable catalog space, then preserve that representation and concentrate lightweight learning on the shopper-image pathway. We formulate the resulting system as \emph{frozen-catalog asymmetric retrieval}. A fixed Sigmoid Loss for Language-Image Pretraining 2 (SigLIP2-L) catalog encoder~\cite{tschannen2025siglip2} defines a persistent target space, while Low-Rank Adaptation (LoRA)~\cite{hu2022lora} and a learned Transformer head~\cite{vaswani2017attention} adapt the query pathway. Hard negatives are mined in the same catalog space to expose the query encoder to near-duplicate products that determine exact stock-keeping unit (SKU) errors. On the primary benchmark, query adaptation improves R@1 from $82.91\%$ for the preprocessing-matched frozen backbone to $85.64\%$, while retaining its catalog embeddings.

Table~\ref{tab:main-retrieval} isolates the query-adaptation gain from pretrained backbone selection. A query-model update can reuse the existing catalog vectors, avoiding the measured $35.7$ minutes required to regenerate 138,188 catalog embeddings. A native 1024-dimensional catalog-adaptation control, matched in output dimension and training recipe, yields $85.64\%$ R@1 compared with $85.50\%$ for a retrained frozen replica ($p=0.75$) on the same recovered gallery. Supplementary Sec.~S3 reports the statistical interval and single-seed scope.

The resulting serving tradeoff is practical. Our image-only retriever exceeds the strongest evaluated external baseline, Marqo-Ecommerce-L~\cite{marqo2024ecommerce}, by $13.78$ R@1 points. Its measured retrieval path takes $29.94$ ms on a single NVIDIA A10G with one-thread Facebook AI Similarity Search (FAISS) over the 138,188-product catalog, excluding network-served VLM reranking. Optional Gemini 2.5 Flash reranking~\cite{gemini2025flash} raises Ours to $90.5\%$, but takes approximately $2.68$ s per query in our network-served measurements. Ours gains only $4.9$ R@1 points from reranking, compared with gains of $15.7$--$24.5$ points for competing retrievers; all but Marqo remain below our image-only accuracy even after reranking. Semantic refinement thus remains optional for Ours, rather than a default serving dependency.

We evaluate on a corpus of actual shopper photographs paired with catalog images, comprising 358,220 curated wild-to-catalog pairs spanning 183,165 products across multiple retailer sources. The primary benchmark searches 6,172 PID-disjoint shopper queries against 138,188 catalog products, with no evaluation PID seen during training. The open-set evaluation combines retrieval quality with measured serving latency and catalog-update cost, moving beyond accuracy on a fixed gallery toward constraints that govern deployment in evolving retail systems.

Our contributions are threefold:
\begin{itemize}
    \item We study exact-product grocery retrieval under a catalog-preserving constraint, first selecting a pretrained foundation and then concentrating lightweight adaptation on the domain-shifted shopper pathway.

    \item We establish a strong low-latency visual operating point, reaching $85.64\%$ R@1, the highest among evaluated image-only retrievers, on a measured $29.94$ ms retrieval path excluding VLM reranking. Optional VLM reranking reaches $90.5\%$ at substantially higher measured latency, making semantic refinement an optional accuracy stage rather than a serving dependency.

    \item We evaluate the accuracy-maintenance tradeoff on a production-derived, open-set 138,188-product grocery benchmark, including a native-dimension catalog-adaptation control, serving costs, and reuse across retailer and multi-object queries.
\end{itemize}

The study connects query-side specialization in a persistent catalog space to retrieval accuracy and avoided index recomputation.
\section{Related Work}
\label{sec:related_work}

Exact-product retrieval intersects fine-grained retail recognition, representation learning, embedding compatibility, and efficient search. We review these areas through the deployment constraints most relevant to our setting, namely improving the query model without invalidating the indexed catalog and preserving an efficient query-time path.

\paragraph{Exact-product recognition in retail.}
Retail vision has long studied matching clean exemplars to products observed in stores. GroZi-120 established grocery in-vitro-to-in-situ recognition~\cite{merler2007grozi}, followed by exemplar-based shelf recognition, mobile product search, and domain-invariant grocery embeddings~\cite{george2014products,shen2012mobile,tonioni2019domain}. Detection datasets address cluttered scenes and dense localization~\cite{franco2017grocery,follmann2018d2s,goldman2019sku110k}, while one-shot recognition, IncreACO, and Products-10K broaden supervision and vocabulary scale~\cite{karlinsky2018oneshot,yang2021increaco,bai2020products10k}. Most of these settings emphasize classification, detection, checkout, or fixed candidate sets. Our focus instead lies in open-set shopper-photo to catalog retrieval where the catalog and retrieval model evolve independently.

\paragraph{Representation and contrastive learning for retrieval.}
Contrastive Language-Image Pretraining (CLIP), ALIGN (A Large-scale ImaGe and Noisy-text embedding), SigLIP and its successor SigLIP2 provide strong transferable representations~\cite{radford2021learning,jia2021align,zhai2023siglip,tschannen2025siglip2}, while self-distillation with no labels (DINO) models offer complementary vision-only features~\cite{caron2021dino,oquab2024dinov2,simeoni2025dinov3}. Retrieval descriptors~\cite{gordo2017endtoend,radenovic2018revisiting}, UniCom~\cite{an2023unicom}, and Marqo-Ecommerce~\cite{marqo2024ecommerce} further specialize representations for instance or product search. Contrastive and metric-learning objectives depend strongly on negative selection~\cite{sohn2016npair,khosla2020supervised,sun2020circle,musgrave2020reality}. Exact-product retrieval makes this choice especially consequential since difficult negatives are often near-identical different-PID variants. We therefore pair unidirectional query-to-catalog contrastive learning with hard negatives mined from the persistent catalog space.

\paragraph{Compatible and asymmetric representations.}
A separate literature studies model evolution without invalidating stored features. Backward-compatible embeddings align new representations with existing ones~\cite{shen2020bct,meng2021compatible,wan2022continual}, while boundary-aware compatibility, stationary representations, and online backfilling reduce model-replacement or gallery-migration cost~\cite{pan2023boundary,biondi2024stationary,seo2025backfilling}. Asymmetric metric learning and cross-model compatibility connect representations produced by different models~\cite{budnik2021asymmetric,shoshan2024crossmodel}, while QuARI learns query-conditioned retrieval-time transformations~\cite{xing2025quari}. LiT locks the image tower while learning a paired text representation~\cite{zhai2022lit}; we instead lock the catalog image tower and adapt the query image tower for exact-PID retrieval. Fixing the catalog space from the outset also removes model-upgrade dependence on gallery migration, whose delay or failure can otherwise interrupt deployment. We evaluate this retail-specific design through pretrained foundation comparisons, query-side adaptation, and measured catalog re-embedding cost.

\paragraph{Efficient retrieval and VLM reranking.}
Faiss and ScaNN enable large-scale similarity search once embeddings are available~\cite{johnson2019billion,guo2020scann}, while multimodal models can refine an initial candidate set with richer reasoning~\cite{liu2025lamra}. Their added inference cost motivates separating a fast image-to-image path from optional semantic refinement. Our system therefore searches a frozen Faiss index by default and uses Gemini 2.5 Flash only to rerank the top ten when the deployment latency budget permits.
\section{Method}
\label{sec:method}

Exact-product retrieval in an evolving retail catalog imposes two requirements beyond matching accuracy: model updates should not invalidate the indexed catalog, and the primary retrieval path should remain inexpensive enough for interactive serving. We address both in two stages: selecting a pretrained retrieval foundation, then treating its catalog space as persistent while concentrating lightweight adaptation on the domain-shifted query pathway. The resulting framework couples frozen-catalog asymmetric learning with catalog-space hard negatives and a direct image-to-image serving path, while richer vision-language model (VLM) reasoning remains optional.

\begin{figure*}[t]
    \centering
    \includegraphics[width=\textwidth]{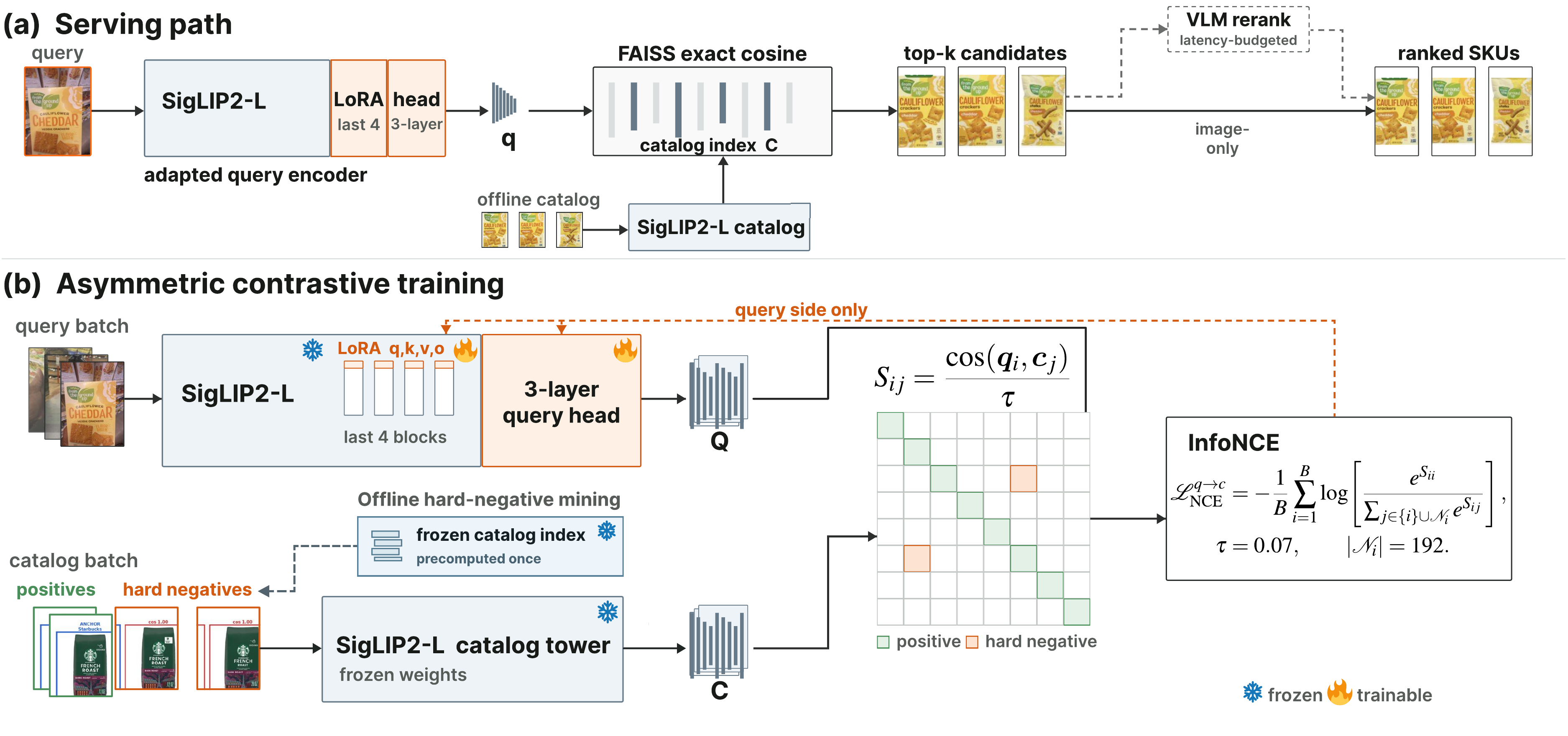}
    \caption{Frozen-catalog asymmetry decouples query specialization from catalog migration. (a) The default image-only path searches a persistent catalog index, with VLM reranking reserved for latency-tolerant requests. (b) Query-to-catalog information noise-contrastive estimation (InfoNCE) updates only query-side Low-Rank Adaptation (LoRA) modules and the query head, while fixed catalog embeddings also define the hard-negative neighborhoods. Model improvement therefore leaves the deployed reference space intact.}
    \label{fig:method}
\end{figure*}

\subsection{Overview and Problem Formulation}
\label{sec:method_overview}

Formally, let the training set consist of matched shopper-query and catalog-image pairs,
\begin{equation}
    \mathcal{D}=\{(x_i^q,x_i^c,y_i)\}_{i=1}^{N},
\end{equation}
where $(x_i^q,x_i^c)$ is a matched query-to-catalog pair and $y_i$ is its product identifier (PID). Each PID identifies one product; correctness requires retrieving the catalog item labeled $y_i$. Similar size, flavor, and formulation variants remain distinct products, making package-level discrimination central.

Figure~\ref{fig:method} summarizes the resulting architecture. The serving path in panel (a) keeps the catalog representation and index persistent while applying learned specialization to the incoming shopper image; optional VLM refinement acts only on the retrieved shortlist. Panel (b) shows how training realizes the same separation: gradients update only the query pathway, while positives and mined hard negatives remain anchored in the fixed catalog space.

The query transform $\mathcal T_q$ applies a fixed foreground standardization before resizing to $512\!\times\!512$, while $\mathcal T_c$ only resizes and normalizes the standardized catalog hero image. The former uses an off-the-shelf background-removal utility~\cite{gatis2020rembg}; it is fixed rather than learned, and the catalog representation remains the direct output of the frozen encoder. Supplementary Sec.~S2 records this input convention together with the model and evaluation configuration.

\subsection{ Pretrained Representation Selection }
 \label{sec:method_selection}

The catalog-preserving constraint makes the choice of pretrained representation consequential: it defines the target space retained during subsequent adaptation. We compare released retrieval encoders on the shopper-to-catalog task and select SigLIP2-L as the foundation. The pretrained comparisons characterize available representations, while Table~\ref{tab:main-retrieval} separately reports the selected backbone before and after query adaptation. Foundation selection requires no catalog-side training.

\subsection{Lightweight Query Adaptation with a Fixed Catalog}
 \label{sec:method_asymmetric}

Both towers are initialized from the SigLIP2-L visual encoder~\cite{tschannen2025siglip2}. The catalog tower $f_{\bar\theta}$ is completely frozen, where $\bar\theta$ denotes fixed pretrained weights. The query tower uses the same initialization but augments its final four encoder blocks with trainable LoRA parameters $\phi$ and adds a three-layer Transformer query head $h_\psi$~\cite{vaswani2017attention}. For a matched pair, the normalized embeddings are
\begin{equation}
\begin{aligned}
    \mathbf q_i &=
    \operatorname{norm}\!\left(
    h_\psi(f_{\bar\theta,\phi}(\mathcal T_q(x_i^q)))
    \right),\\
    \mathbf c_i &=
    \operatorname{norm}\!\left(
    f_{\bar\theta}(\mathcal T_c(x_i^c))
    \right),
\end{aligned}
\label{eq:embeddings}
\end{equation}
where $\mathbf q_i,\mathbf c_i\in\mathbb{R}^{1024}$ and
$\operatorname{norm}(\mathbf z)=\mathbf z/\lVert\mathbf z\rVert_2$.
Stacking the batch embeddings gives $\mathbf Q$ and $\mathbf C$, with similarity matrix $\mathbf S=\mathbf Q\mathbf C^\top$ as depicted in Fig.~\ref{fig:method}.

LoRA modules are inserted into the query, key, value, and output projections of the final four query-encoder blocks. For a pretrained projection $\mathbf W_0$,
\begin{equation}
    \widetilde{\mathbf W}
    = \mathbf W_0 + \frac{\alpha}{r}\mathbf B\mathbf A,
    \qquad r=16,\quad \alpha=32,
\label{eq:lora}
\end{equation}
where only the low-rank factors $\mathbf A$ and $\mathbf B$ are optimized. The three-layer query head is also trainable; its parameters are separate from the LoRA adapter count. The catalog tower receives no gradient and has no catalog-side projection head in the final model.

For a batch of $B$ matched pairs, we minimize a unidirectional query-to-catalog information noise-contrastive estimation (InfoNCE) objective,
\begin{equation}
\mathcal L_{q\rightarrow c}
= -\frac{1}{B}\sum_{i=1}^{B}
\log
\frac{\exp(\mathbf q_i^\top \mathbf c_i/\tau)}{\sum_{j=1}^{B}\exp(\mathbf q_i^\top \mathbf c_j/\tau)},
\qquad \tau=0.07.
\label{eq:infonce}
\end{equation}
Training uses distributed all-gather over catalog embeddings, giving 192 in-batch catalog candidates per query under the final configuration. Catalog embeddings are detached from the graph, so optimization modifies only the query-side LoRA parameters and query head.

\subsection{Catalog-Space Hard Negatives}
\label{sec:method_hard_negatives}

Random batches rarely contain different-PID products from the same visual neighborhood by chance during contrastive training. Exact-PID errors, however, typically involve products already nearby in the fixed catalog representation. We therefore mine, for every catalog anchor $i$, its nearest products with a different PID,
\begin{equation}
    \mathcal N_i^{\text{hard}}
    = \operatorname{TopK}_{j:\,y_j\neq y_i}
      \mathbf c_i^\top\mathbf c_j,
\end{equation}
and construct training groups that deliberately place these near-duplicate products in the same contrastive batch. Mining is performed in the same frozen space used at deployment, so the identity of a hard negative remains stable throughout query-side training. Figure~\ref{fig:hard-negatives} shows different-PID products with cosine similarity near one, exposing the tight visual neighborhoods that make exact-product retrieval difficult. Supplementary Sec.~S3 provides additional mined examples.

\subsection{Optimization and Persistent-Index Inference}
\label{sec:method_training}

The selected model is trained for 8,000 optimizer steps with AdamW, 500-step warmup followed by cosine decay, and gradient clipping. Training updates only the query-side LoRA modules and Transformer head. Catalog embeddings are computed once with $f_{\bar\theta}$ and stored in a normalized FAISS~\cite{johnson2019billion} inner-product index.

At inference, a shopper image is encoded once to obtain $\mathbf q$ and exact nearest-neighbor search returns
\begin{equation}
    \operatorname{TopK}_{j}\ \mathbf q^\top \mathbf c_j.
\end{equation}
A query-model update changes neither $\mathbf C$ nor the existing FAISS index. New products require a frozen catalog forward pass and an index append; modified catalog images likewise require updating their affected vectors. Existing, unchanged products do not require re-embedding after a query-model update. An optional VLM stage may rerank the retrieved top-$K$ candidates when the application can afford additional latency; the default path remains pure image-to-image retrieval.
\section{Experiments}
\label{sec:experiments}
\begin{table*}[t]
\centering
\caption{Image-only retrieval on 6,172 unseen-PID shopper queries against 138,188 products. External methods are evaluated as released and do not share a matched in-domain training recipe. The SigLIP2-L reference shares our query foreground standardization; the native 1024-d control is reported separately. R@$k$ means recall at rank $k$, MRR means mean reciprocal rank, and ViT means Vision Transformer.}
\label{tab:main-retrieval}
\setlength{\tabcolsep}{8pt}
\begin{tabular}{lcccc}
\toprule
Method & R@1 $\uparrow$ & R@5 $\uparrow$ & R@10 $\uparrow$ & MRR $\uparrow$ \\
\midrule
OpenAI CLIP-L/14 & 55.44 & 80.61 & 85.64 & 0.6633 \\
DINOv3-L & 53.84 & 78.40 & 84.09 & 0.6431 \\
UniCom ViT-L/14 & 62.38 & 84.61 & 89.05 & 0.7192 \\
Marqo-Ecommerce-L & 71.86 & 90.39 & 93.29 & 0.8004 \\
LoRA-adapted CLIP-B/16 & 61.41 & 80.70 & 84.67 & 0.6980 \\
SigLIP2-L (unadapted, query cutout) & 82.91 & 94.04 & 94.85 & 0.8782 \\
\midrule
Ours & \textbf{85.64} & 95.88 & 96.82 & \textbf{0.9028} \\
\bottomrule
\end{tabular}
\end{table*}
\begin{figure*}[t]
    \centering
    \includegraphics[width=\textwidth]{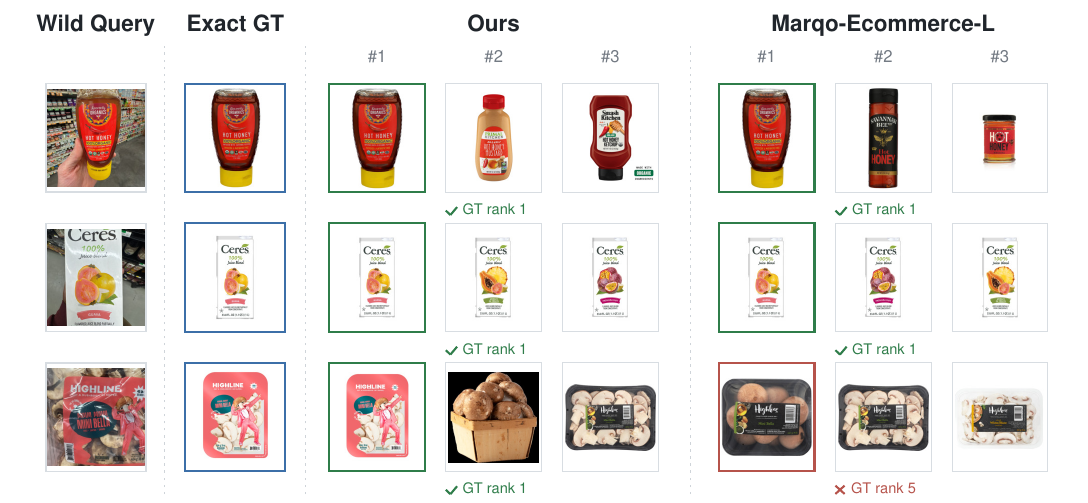}
    \caption{Exact-product retrieval depends on local PID ordering after the product family is recognized. Under the wild-to-catalog shift, methods resolve hot-honey and guava queries, while the mushroom case separates their behavior: Ours ranks the exact PID first and Marqo-Ecommerce-L ranks it fifth among package variants. Ground-truth (GT) rank denotes the exact PID's position in each method's unchanged full-gallery output.}
    \label{fig:main-qualitative}
\end{figure*}
\begin{figure}[t]
    \centering
    \includegraphics[width=\columnwidth]{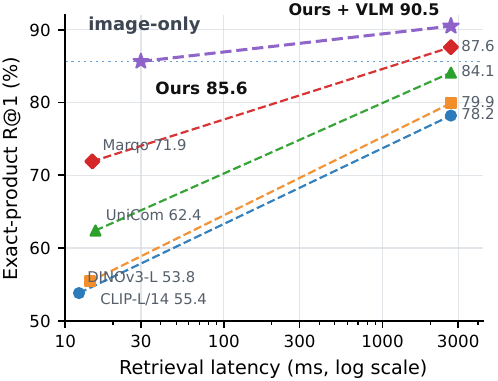}
    \caption{Accuracy--latency operating points for image-only retrieval and optional top-10 VLM refinement. Ours achieves $85.64\%$ R@1 on the measured $29.94$ ms image-only path; network-served Gemini 2.5 Flash increases R@1 to $90.5\%$ at approximately $2.68$ s. Dashed segments connect evaluated endpoints and are not intermediate operating-point measurements. The VLM-side timing uses the measured network-served refinement budget, not independently profiled per-baseline VLM latencies.}
    \label{fig:vlm-dependence}
\end{figure}

We evaluate the two-stage design in Sec.~\ref{sec:method}, first comparing pretrained retrieval foundations and then measuring query adaptation within the selected catalog space. We pair retrieval accuracy with serving and catalog re-embedding measurements, and examine additional retailers, public catalog growth, and shelf queries. The native 1024-dimensional catalog-adaptation control is reported in Sec.~\ref{subsec:ablations}.

\subsection{Experimental Setup}
\label{subsec:setup}

\paragraph{Datasets and protocol.}
Our production-derived grocery corpus contains 358,220 curated wild-to-catalog pairs across multiple retailer sources, spanning 183,165 product identifiers (PIDs), 2,832 categories, and 28,507 brands. Training uses approximately 225,000 pairs with PID-disjoint validation and test partitions. We anonymize the primary retailer as Retailer A and the additional retailers as Retailers B and C. Retailer A begins with 6,999 shopper photographs, is reduced to 6,172 unique-PID queries, and searches a 138,188-PID union catalog; none of its evaluation PIDs overlaps the 137,211 training PIDs. Retailers B and C contribute 26,082 and 3,255 PID-disjoint queries against 156,351 and 35,096 successfully indexed products, respectively. Products-10K supplies a public catalog-growth check. Together, these settings test open-set retrieval at practical industry scale, cross-retailer transfer, and index maintenance. Supplementary Sec.~S1 details the splits, gallery policy, and identity checks.

\paragraph{Comparisons and implementation.}
OpenAI CLIP-L/14~\cite{radford2021learning}, DINOv3-L~\cite{simeoni2025dinov3}, UniCom ViT-L/14~\cite{an2023unicom}, and Marqo-Ecommerce-L~\cite{marqo2024ecommerce} use released checkpoints and are not adapted by us; the LoRA-adapted CLIP-B/16 comparison system is also evaluated as fixed. Every method uses the same query and gallery identities with its prescribed image transform, and normalized embeddings are ranked by exact FAISS inner product. The native 1024-dimensional catalog-adaptation control is detailed in Supplementary Sec.~S3. Training runs on NVIDIA A100 graphics processing units (GPUs), with distributed all-gather yielding 192 catalog candidates per query. Optional reranking uses Gemini 2.5 Flash over the top ten. Serving latency is measured on NVIDIA A10G; the reported $29.94$ ms retrieval latency includes the recorded query transform, encoding, and exact search, and excludes VLM reranking. Supplementary Sec.~S2 records the model, input, and baseline configurations.

\paragraph{Evaluation controls.}
All primary queries have one exact target PID in the candidate gallery, with no PID shared with training. Every method searches the same candidate identities using exact normalized inner products. External checkpoints retain their prescribed transforms and are not trained under a common in-domain recipe. Table~\ref{tab:main-retrieval} reports image-only retrieval; optional VLM refinement is shown in Fig.~\ref{fig:vlm-dependence}.

\paragraph{Metrics.}
Recall at rank $k$ (R@$k$) is the fraction of queries retrieving the exact PID among the top $k\in\{1,5,10\}$ entries; mean reciprocal rank (MRR) averages the reciprocal of the ground-truth rank. R@1 is primary for the exact-product workflow using the first returned SKU. Serving latency and catalog-update cost are reported separately.

\subsection{Open-Set Retrieval with a Persistent Catalog}
\label{subsec:results}

 \paragraph{Foundation selection and query adaptation.}
The pretrained comparisons establish the retrieval foundation before query-side learning. The selected SigLIP2-L representation reaches $82.91\%$ R@1 without adaptation. With its catalog embeddings fixed, LoRA and the query head increase R@1 to $85.64\%$ and MRR from $0.8782$ to $0.9028$ (Table~\ref{tab:main-retrieval}). R@5 and R@10 also improve over the preprocessing-matched unadapted backbone. Query adaptation therefore improves the first-result ordering central to exact-product matching.

 \paragraph{External comparison.}
Table~\ref{tab:main-retrieval} establishes the image-only operating point before external reasoning. Ours reaches $85.64\%$ R@1 and $0.9028$ MRR, exceeding Marqo-Ecommerce-L by $13.78$ R@1 points under the reported configurations. The preprocessing-matched backbone comparison above isolates the additional gain from query adaptation. The margin is largest where the exact-product workflow acts, at the first returned SKU, while R@5 and R@10 remain above $95\%$. The fuller protocol, backbone reference, and baseline configurations in Supplementary Secs.~S1--S2 and Sec.~\ref{subsec:ablations} retain the context for this comparison without widening the main table.

\paragraph{Exact-product qualitative.}
Figure~\ref{fig:main-qualitative} places the methods under the shopper-to-catalog appearance shift that defines the task. Once semantic recognition has localized the right product family, exact-PID retrieval depends on ordering nearly interchangeable packages correctly. The mushroom example makes that distinction visible: Ours ranks the target first, while Marqo places it fifth within a plausible local neighborhood. The evidence motivates the catalog-space analysis in Sec.~\ref{subsec:ablations}, rather than treating success as coarse product recognition. Supplementary Sec.~S4 broadens the view to independent full-gallery neighborhoods, and Sec.~S5 examines the appearance-only boundary exposed by the remaining misses.
\subsection{Serving Efficiency and Catalog Evolution}
\label{subsec:applications}

\paragraph{Accuracy-latency operating points.}
Figure~\ref{fig:vlm-dependence} places image-only retrieval and optional top-10 Gemini 2.5 Flash~\cite{gemini2025flash} reranking on an accuracy-latency view. Ours reaches $85.64\%$ R@1 at $29.94$ ms without a VLM and $90.5\%$ when seconds-scale refinement is permitted. The image-only point already exceeds the VLM-assisted UniCom, CLIP-L/14, and DINOv3-L endpoints, leaving semantic refinement optional for the strongest visual operating point. Supplementary Sec.~S8 provides the base-to-refined breakdown.

\paragraph{Catalog maintenance and growth.}
A query-model update changes no stored catalog vector. Re-encoding the evaluated 138,188-product catalog after a catalog-side change takes approximately $35.7$ minutes. New products remain local updates with one frozen catalog forward pass followed by an index append. For the public Products-10K check~\cite{bai2020products10k}, we train on its training split, freeze both towers, withhold 500 evaluation identities from the initial gallery, and then append them without retraining or recomputing existing embeddings. R@1 changes from $67.25\%$ to $66.75\%$ with existing catalog vectors unchanged. The gallery-growth result is descriptive rather than a controlled estimate of gallery-size effects. Supplementary Secs.~S7 and~S10 detail the timing and protocol.

\begin{table}[t]
\centering
\caption{Measured online retrieval and catalog maintenance. The $29.94$ ms path comprises the recorded remaining query transform, encoding, and exact search, and excludes VLM reranking; foreground removal is not independently timed.}
\label{tab:serving-efficiency}
\small
\setlength{\tabcolsep}{4.0pt}
\begin{tabular}{lr}
\toprule
Operation & Measured time \\
\midrule
Image-only retrieval & \textbf{29.94 ms / query} \\
Network-served VLM reranking & $\sim$2.68 s / query \\
New-product encode + append & 15.55 ms / product \\
Catalog re-embedding & 35.7 min \\
\bottomrule
\end{tabular}
\end{table}

\begin{figure}[ht]
    \centering
    \includegraphics[width=0.76\columnwidth]{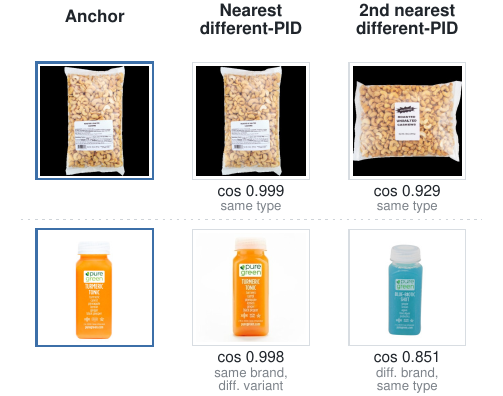}
    \caption{Catalog-space hard negatives concentrate learning where exact-PID decisions are made. Different products can have cosine similarity near one despite package-level distinctions, so placing these neighbors in the same query-side batches supplies discrimination that random sampling rarely exposes.}
    \label{fig:hard-negatives}
\end{figure}
\paragraph{Additional-retailer evaluations.}
The unchanged query-adapted checkpoint transfers to 26,082 PID-disjoint Retailer B queries against 156,351 successfully indexed products and 3,255 PID-disjoint Retailer C queries against 35,096 successfully indexed products. It reaches $82.17\%$ and $88.02\%$ R@1, respectively, without retailer-specific adaptation or a changed catalog representation. Supplementary Sec.~S6 records the complete metrics for both retailers.
\paragraph{Query-shift stress test.}
The shelf experiment examines whether the same retriever, trained only on single-product wild-to-catalog pairs, can be composed into a multi-object system without retraining. After checkpoint selection, the retrieval weights and catalog index remain fixed. You Only Look Once version 3 (YOLOv3)~\cite{yolov3} first localizes products in each cluttered shelf image. Each detected box is cropped, passed through the same query preprocessing and encoder used for single-product retrieval, and searched independently against the unchanged 4,580-product catalog. The detector recovers 430 of 500 targets. Conditional R@1 evaluates retrieval among detected targets, while end-to-end R@1 also counts detector misses. Ours reaches $84.7\%$ conditional R@1 and $72.8\%$ end to end without shelf-specific adaptation or catalog re-embedding. Specialized Marqo remains stronger at $94.4\%$ conditional R@1 and $81.2\%$ end-to-end R@1 under the same detections, leaving query-side shelf specialization as the remaining extension while the catalog stays fixed. Supplementary Fig.~S3 visualizes the detection, crop, and retrieval stages.
\subsection{Design Analysis of Catalog Persistence and Rank-One Discrimination}
\label{subsec:ablations}

\begin{table}[t]
\centering
\caption{Catalog adaptation at fixed 1024-d output. Both models use the same training recipe and recovered 137,948-image gallery. Primary shopper R@1 differences are not statistically significant ($p=0.75$); results are from one seed.}
\label{tab:catalog-control-1024}
\scriptsize
\setlength{\tabcolsep}{3.0pt}
\begin{tabular}{lrrr}
\toprule
Catalog & Shopper R@1 & Shopper R@5 & Product R@1 \\
\midrule
Frozen replica & 85.50 & \textbf{95.90} & \textbf{89.54} \\
Trainable 1024-d LoRA & \textbf{85.64} & 95.41 & 88.64 \\
\bottomrule
\end{tabular}
\end{table}
\paragraph{Dimension-matched catalog adaptation.}
To examine catalog-side adaptation while holding the embedding dimension fixed, we compare a frozen-catalog replica with a native 1024-dimensional trainable catalog encoder. The trainable control adds zero-initialized rank-16 LoRA adapters to the final four catalog blocks without introducing a new catalog projection head. Both configurations share the seed, query pathway, hard-negative bank, optimization schedule, fixed 8,000-step checkpoint, and a separately recovered 137,948-image gallery (Table~\ref{tab:catalog-control-1024}). On 6,172 shopper queries, the trainable catalog reaches $85.64\%$ R@1 versus $85.50\%$ for the frozen replica, a difference of $+0.15$ percentage points (paired bootstrap 95\% confidence interval (CI) $[-0.65,+0.94]$; exact McNemar $p=0.75$). The comparison does not demonstrate equivalence, nor does it measure variation across training seeds. On the secondary 45,954-product benchmark, the frozen replica is higher by $0.90$ points. Catalog-side adaptation thus provides no statistically significant primary R@1 improvement in the evaluated run, while a frozen query-model release can reuse the existing catalog vectors. Supplementary Sec.~S3 gives the detailed protocol and the earlier, dimension-confounded 256-d comparisons separately.

\paragraph{Catalog-space confusions and hard-negative sampling.}
The qualitative results expose a finer source of error once the correct product family has been identified. Figure~\ref{fig:hard-negatives} shows packaging-discriminable different-PID neighbors with cosine similarity approaching one in the frozen mining space, suggesting that exact matching often depends on distinctions within an already tight local catalog neighborhood. The sampler in Sec.~\ref{sec:method_hard_negatives} deliberately places such competitors in the same contrastive batches rather than relying on their accidental occurrence under random sampling. In the separate held-out recipe study, catalog-mined hard negatives improve R@1 by $1.66$ points for the frozen configuration and $1.61$ points for the 256-dimensional trainable alternative, each relative to random negatives in its own setting (Supplementary Sec.~S3). Supplementary Sec.~S3 shows further mined neighborhoods.
\section{Discussion}
\label{sec:discussion}
\label{sec:limitations}

The central result is an accuracy-maintenance operating point in which strong image-only R@1 is obtained while the catalog remains reusable across query-model upgrades. The native 1024-dimensional trainable-catalog control does not significantly improve primary shopper-query R@1, although the confidence interval does not establish equivalence. The $35.7$-minute rebuild measurement and retailer, growth, and shelf evaluations further characterize reuse without catalog migration.

\paragraph{Limitations.}
The catalog comparison uses one training seed and the matched control is evaluated on a recovered gallery; no full joint fine-tuning or backward-compatible training baseline is available. The external retrieval baselines retain their own preprocessing and do not receive the same in-domain fine-tuning, so their performance differences are not isolated training effects. The full external-baseline suite covers only Retailer A. Unpackaged produce remains difficult under appearance-only matching (Supplementary Sec.~S5). The shelf setting adds detector errors and query shift without shelf-specific adaptation. Longitudinal query-model upgrades remain untested. Finally, the reported 29.94 ms path does not include an independently measured foreground-removal cost, VLM measurements use network-served inference, and exact FAISS search at the evaluated scale does not establish behavior for substantially larger distributed catalogs.

\paragraph{Future work.}
Appearance-ambiguous PIDs may benefit from shelf context, store assortment, metadata, or other multimodal cues without moving catalog vectors. Larger galleries motivate approximate or distributed search and lightweight local rerankers. Catalog preservation outside grocery retrieval remains to be examined.

\section{Conclusion}
\label{sec:conclusion}

We studied exact-product retrieval by adapting the shopper-query pathway while retaining pretrained catalog embeddings. Catalog-space hard negatives aid fine-grained discrimination, and image-only R@1 reaches $85.64\%$. The dimension-matched catalog-control result reveals no statistically significant primary R@1 improvement in the evaluated run. Catalog reuse thereby avoids collection-wide re-embedding after query-model updates.
\clearpage
\setlength{\textfloatsep}{9pt plus 2pt minus 2pt}
\setlength{\dbltextfloatsep}{9pt plus 2pt minus 2pt}
\setlength{\floatsep}{8pt plus 2pt minus 2pt}
\setlength{\intextsep}{8pt plus 2pt minus 2pt}
\renewcommand{\topfraction}{0.95}
\renewcommand{\dbltopfraction}{0.95}
\renewcommand{\textfraction}{0.05}
\setcounter{section}{0}
\setcounter{subsection}{0}
\setcounter{figure}{0}
\setcounter{table}{0}
\setcounter{equation}{0}
\renewcommand{\thesection}{S\arabic{section}}
\renewcommand{\thefigure}{S\arabic{figure}}
\renewcommand{\thetable}{S\arabic{table}}
\renewcommand{\theequation}{S\arabic{equation}}
\renewcommand{\theHsection}{supp.\arabic{section}}
\renewcommand{\theHfigure}{supp.\arabic{figure}}
\renewcommand{\theHtable}{supp.\arabic{table}}
\renewcommand{\theHequation}{supp.\arabic{equation}}
\twocolumn[{
  \phantomsection
  \pdfbookmark[0]{Supplementary Material}{supplementary}
  \begin{center}
    {\Large\bfseries Supplementary Material\par}
    \vspace{12pt}
  \end{center}
}]

\section{Dataset Construction and Open-Set Evaluation}
\label{supp:dataset}

Sec.~4.1 reports the headline dataset sizes. The additional details needed to interpret those results concern identity separation, gallery construction, and target coverage. The source pool contains 358,220 curated wild-to-catalog pairs spanning 183,165 product identifiers, 2,832 categories, and 28,507 brands. Training uses approximately 225,000 pairs with 137,211 distinct training product identifiers (PIDs). Retrieval uses recall at rank $k$ (R@$k$), with top-one recall denoted R@1, and mean reciprocal rank (MRR).

\begin{table}[!t]
\centering
\caption{Evaluation resources and gallery scales. Every evaluation split preserves PID-level separation from training.}
\label{tab:supp-data}
\small
\setlength{\tabcolsep}{3.3pt}
\begin{tabular}{lrr}
\toprule
Split / resource & Queries or pairs & Catalog / PIDs \\
\midrule
Curated source pool & 358,220 pairs & 183,165 PIDs \\
Training & $\sim$225,000 pairs & 137,211 PIDs \\
Retailer A benchmark & 6,172 queries & 138,188 products \\
Retailer B evaluation & 26,082 queries & 156,351 products \\
Retailer C evaluation & 3,255 queries & 35,096 products \\
Shelf stress test & 500 targets & 4,580 products \\
\bottomrule
\end{tabular}
\end{table}

Retailer A begins from 6,999 validated shopper photographs and is reduced deterministically to one query per PID. Exact PID equality defines correctness, so visually similar size, flavor, formulation, or package variants remain negatives. Every retained query has its target represented in the corresponding gallery. Retailers B and C follow the same identity-level exclusion principle, with 26,082 and 3,255 query PIDs disjoint from the training PID set and 156,351 and 35,096 successfully indexed catalog products, respectively. The protocol therefore evaluates unseen product identities rather than memorized stock-keeping units (SKUs).

\section{Implementation and Evaluation Details}
\label{supp:implementation}

Table~\ref{tab:supp-model} summarizes the query-side Low-Rank Adaptation (LoRA) configuration and frozen-catalog implementation. The table is included as a reproducibility reference rather than as a second architecture description.

\begin{table}[!t]
\centering
\caption{Implementation summary for the two retrieval pathways. Only the query pathway is trainable; q/k/v/o abbreviates query/key/value/output projections.}
\label{tab:supp-model}
\scriptsize
\setlength{\tabcolsep}{3pt}
\begin{tabularx}{\columnwidth}{@{}l>{\raggedright\arraybackslash}X>{\raggedright\arraybackslash}X@{}}
\toprule
 & Query pathway & Catalog pathway \\
\midrule
Backbone & SigLIP2-L & SigLIP2-L \\
Adaptation & LoRA in q/k/v/o of final 4 blocks; $r=16$, $\alpha=32$ & None \\
Head & 3-layer Transformer & None \\
Embedding & 1024-d, $\ell_2$ normalized & 1024-d, $\ell_2$ normalized \\
Trainable & LoRA + query head & No \\
Serving & Encoded per query & Precomputed persistent vectors \\
\bottomrule
\end{tabularx}
\end{table}

Training uses query-to-catalog information noise-contrastive estimation (InfoNCE) with $\tau=0.07$, distributed all-gather yielding 192 catalog candidates per query, and detached catalog embeddings. The selected checkpoint is optimized for 8,000 steps with AdamW, a 500-step warmup followed by cosine decay, and gradient clipping at $1.0$. The fixed query image handling described in the main Method is held constant across training and evaluation.

The index-breaking comparison uses the same data and optimization schedule but replaces the persistent native target representation with a trainable 256-dimensional target head.   The comparison does not isolate the effect of freezing, since catalog-side training and dimensionality change together. External encoders are evaluated as released checkpoints on identical query and gallery identities while retaining their prescribed image transforms.

\section{Catalog Persistence and Local Exact-PID Discrimination}
\label{supp:controls}

\paragraph{Native 1024-dimensional catalog control.}
We retrain a frozen-catalog replica and a native 1024-dimensional trainable-catalog control using the same seed (42), 225,185 valid pairs, catalog hard-negative bank, batch of 192 candidates, 500-step warmup, cosine schedule, and fixed stopping step 8,000. The trainable control adds zero-initialized rank-16, scale-32 LoRA modules to the query/key/value/output projections of the catalog encoder's last four blocks and retains the native pooled representation. The query path and preprocessing do not change; only the trainable control receives catalog-side gradients.

\begin{table}[t]
\centering
\caption{Matched native 1024-dimensional catalog control. Both configurations use the same recovered 137,948-image gallery; the secondary benchmark measures product R@1. Results are from one seed per model.}
\label{tab:supp-native-control}
\scriptsize\setlength{\tabcolsep}{3pt}
\begin{tabular}{lrrr}
\toprule
Catalog & Shopper R@1 & Shopper R@5 & Product R@1 \\
\midrule
Frozen replica & 85.50 & \textbf{95.90} & \textbf{89.54} \\
Trainable 1024-d LoRA & \textbf{85.64} & 95.41 & 88.64 \\
\bottomrule
\end{tabular}
\end{table}

The paired trainable-minus-frozen shopper R@1 difference is $+0.15$ percentage points (10,000-resample paired-bootstrap 95\% confidence interval (CI) $[-0.65,+0.94]$; exact McNemar $p=0.75$). The secondary product R@1 difference is $-0.90$ points. Confidence intervals characterize uncertainty over the observed queries, not across training seeds. The original catalog contained 138,188 PIDs and 138,176 stored vectors; 137,948 files were recovered for the matched evaluation, leaving two primary queries without target images, counted as misses for both systems. The recovered-gallery evaluation is not pooled with the primary stored-vector results. Query-only updates retain catalog vectors; catalog-LoRA updates require re-embedding.

\paragraph{Separate negative-sampling ablation.}
An earlier recipe study compares a 1024-d frozen configuration with a 256-d trainable target across three settings on 45,954 held-out PIDs. Their cross-configuration accuracy difference cannot isolate freezing because catalog adaptation and embedding dimension change together. Within each setting, however, the comparison between random negatives and catalog hard negatives isolates the negative-sampling recipe under that architecture.

\begin{table}[t]
\centering
\caption{Separate, earlier negative-sampling study: held-out R@1 on 45,954 PIDs. The cross-column difference is dimension-confounded; within-column differences compare negative-sampling recipes.}
\label{tab:supp-recipes}
\scriptsize\setlength{\tabcolsep}{3.0pt}
\begin{tabular}{@{}p{0.46\columnwidth}cc@{}}
\toprule
Training configuration & Frozen 1024-d & Trainable 256-d \\
\midrule
Random negatives & 87.86 & 85.79 \\
Catalog hard negatives & \textbf{89.52} & \textbf{87.40} \\
Hard negatives + rotation/masked-autoencoder (MAE) masking & 89.37 & 86.76 \\
\bottomrule
\end{tabular}
\end{table}

Catalog hard negatives increase R@1 by $1.66$ and $1.61$ points in the frozen and trainable recipe comparisons, respectively. Rotation ($\pm20^\circ$) and MAE-style query patch masking (ratio $0.4$) do not improve their selected settings at the fixed budget. Neither study establishes repeatability across training seeds.

\begin{figure}[t]
\centering
\includegraphics[width=\columnwidth]{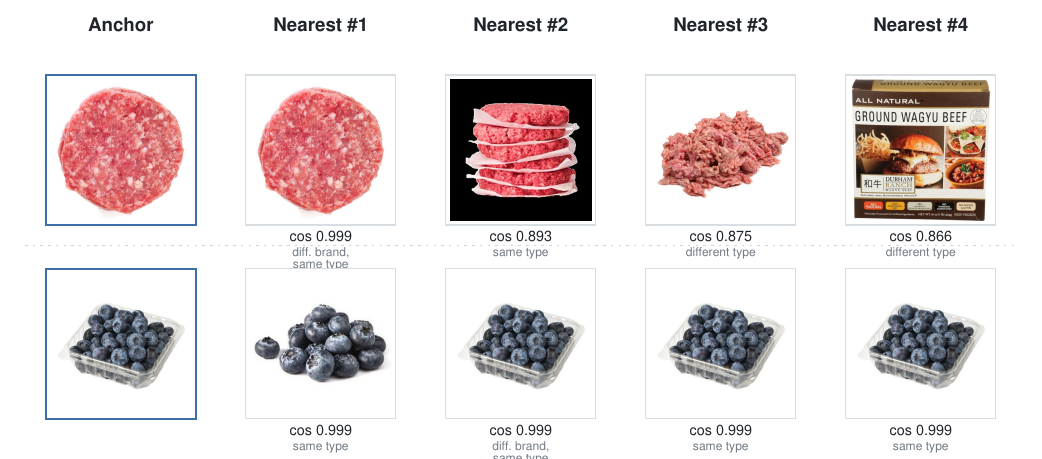}
\caption{Additional catalog-mined neighborhoods. Different-PID products can approach cosine similarity one, concentrating training on local exact-PID distinctions.}
\label{fig:supp-hard-negatives}
\end{figure}

The catalog neighborhoods make the sampler's role concrete. Figure~\ref{fig:supp-hard-negatives} shows additional different-PID products occupying extremely tight cosine neighborhoods.

\section{Additional Exact-Product Retrieval Neighborhoods}
\label{supp:qualitative}

\begin{figure*}[!t]
    \centering
    \includegraphics[width=0.86\textwidth]{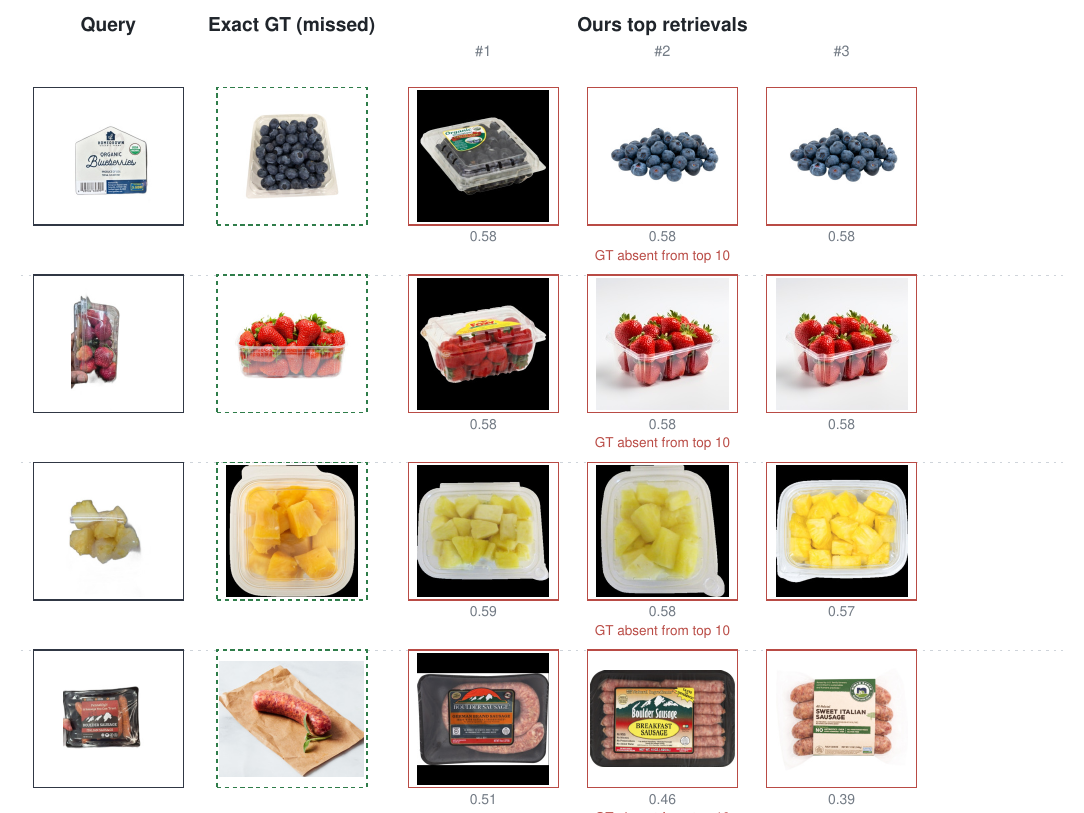}
    \caption{Residual errors separate appearance ambiguity from ordinary fine-grained mistakes. Three unpackaged-produce queries admit several nearly indistinguishable catalog PIDs, placing exact identity near an image-only limit; the packaged row retains discriminative cues but is misordered. All candidates and ranks come from saved full-gallery outputs.}
    \label{fig:supp-failure-neighborhoods}
\end{figure*}

Figure~\ref{fig:supp-failure-neighborhoods} complements the successful examples in the main paper with four archived queries that remain difficult after retrieval reaches the correct semantic neighborhood. Each missed target is shown beside its highest-ranked alternatives from saved full-gallery outputs.

The retrieved alternatives are semantically plausible rather than gross category mistakes. Several catalog identities can be visually compatible with each loose-produce query, whereas the packaged example retains finer product-specific cues. Sec.~S5 examines the resulting appearance-only boundary.

\section{Residual Failures and the Appearance-Only Limit}
\label{supp:failures}

Three of the four retained top-10 misses in Fig.~\ref{fig:supp-failure-neighborhoods} are unpackaged blueberries, strawberries, and pineapple products. Their exact catalog PIDs may differ even when the photographed item and several entries provide almost no product-specific visual evidence beyond produce type. The packaged sausage row confirms that conventional fine-grained mistakes remain possible and is qualitatively distinct from the produce ambiguity.

Every query remains part of the aggregate metrics and no post hoc packaging filter is introduced. The four archived cases are not a dataset-wide frequency estimate. They ground the limitation discussed in the main paper in observed retrieval neighborhoods. Shelf location, store assortment, metadata, or other context could resolve some of these ambiguities without requiring the catalog representation to move.

\section{Additional-Retailer Evaluations}
\label{supp:retailer}

The unchanged 8,000-step query-adapted checkpoint is evaluated beyond Retailer A while retaining the same frozen-catalog operating point. Table~\ref{tab:supp-retailer} reports the complete retrieval metrics for the two additional retailers. No retailer-specific adaptation is performed.

\begin{table}[!t]
\centering
\caption{Additional-retailer retrieval with the unchanged query-adapted checkpoint. The main paper reports R@1; the complete recall-at-rank-$k$ (R@$k$) and mean reciprocal rank (MRR) values are retained here.}
\label{tab:supp-retailer}
\scriptsize
\setlength{\tabcolsep}{3.0pt}
\begin{tabular}{lrrrr}
\toprule
Evaluation & R@1 & R@5 & R@10 & MRR \\
\midrule
Retailer B & 82.17 & 96.55 & 97.86 & 0.8857 \\
Retailer C & 88.02 & 97.60 & 98.56 & 0.9252 \\
\bottomrule
\end{tabular}
\end{table}

All Retailer B query PIDs are disjoint from the 137,211 training PIDs, every retained target is present in the gallery, and six catalog images out of 156,357 scoped products failed to fetch before indexing. All 3,255 Retailer C query PIDs are likewise training-PID-disjoint, every retained target is present, and 35,096 of 35,098 scoped catalog products are successfully indexed. The evaluations therefore broaden the transfer check over unseen product identities without claiming that either retailer is entirely absent from the training corpus.

\begin{figure*}[!t]
    \centering
    \includegraphics[width=0.86\textwidth]{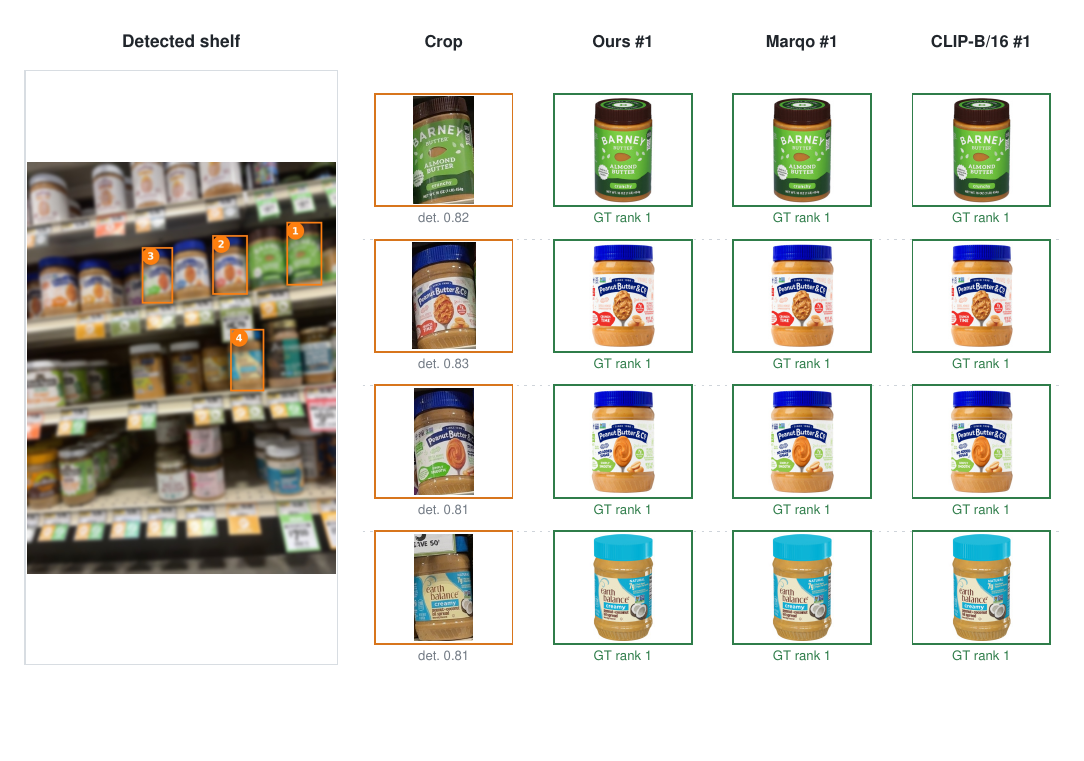}
    \caption{Shelf retrieval for four matched detections. The overview is blurred to protect proprietary retail imagery; evaluated crops remain visible. Table~\ref{tab:multiobject} gives the aggregate comparison.}
    \label{fig:supp-shelf}
\end{figure*}

\section{Serving and Catalog-Maintenance Measurements}
\label{supp:serving}

The main paper reports the aggregate online and maintenance costs. Table~\ref{tab:supp-serving} reports the 29.94 ms image-only retrieval path, including recorded query preprocessing but excluding vision-language model (VLM) reranking, alongside catalog maintenance.

\begin{table}[!t]
\centering
\caption{Measured serving and catalog-maintenance costs on the evaluated hardware.}
\label{tab:supp-serving}
\small
\setlength{\tabcolsep}{4.0pt}
\begin{tabular}{lr}
\toprule
Operation & Measured time \\
\midrule
Reported image-only path & \textbf{29.94 ms} \\
New-product catalog encode + append & 15.55 ms / product \\
Catalog re-embedding & 35.7 min \\
Network-served VLM reranking & $\sim$2.68 s / query \\
\bottomrule
\end{tabular}
\end{table}

The recorded remaining query transform takes $0.84$ ms, the query encoder takes $21.70$ ms, and one-thread exact FAISS (Facebook AI Similarity Search) lookup takes $7.40$ ms, summing to $29.94$ ms. No independent background-removal timing entry is available. The measurements separate per-query serving, local product insertion, and collection-wide migration. A query-model release leaves stored catalog vectors intact, while an index-breaking target update requires the full rebuild. New products remain local additions through one frozen catalog forward pass and an index append.

\section{Optional VLM Refinement}
\label{supp:vlm}

The optional VLM stage reranks only the top-ten shortlist produced by the visual retriever. Table~\ref{tab:supp-vlm} records the exact image-only and reranked R@1 endpoints used in the main accuracy-latency figure.

\begin{table}[!t]
\centering
\caption{Image-only and top-10 VLM-reranked R@1 endpoints.}
\label{tab:supp-vlm}
\small
\setlength{\tabcolsep}{3.4pt}
\begin{tabular}{lccc}
\toprule
Retriever & Image-only & +VLM & Gain \\
\midrule
DINOv3-L & 53.8 & 78.2 & +24.4 \\
CLIP-L/14 & 55.4 & 79.9 & +24.5 \\
UniCom & 62.4 & 84.1 & +21.7 \\
Marqo-Ecommerce-L & 71.9 & 87.6 & +15.7 \\
Ours & \textbf{85.6} & \textbf{90.5} & \textbf{+4.9} \\
\bottomrule
\end{tabular}
\end{table}

The smaller lift for Ours reflects the stronger visual starting point. The application can therefore use the millisecond image-only path by default and invoke network-served semantic refinement only when the additional latency is acceptable.

\section{Multi-Object Shelf Query Shift}
\label{supp:shelf}

You Only Look Once version 3 (YOLOv3)~\cite{yolov3} supplies boxes to the fixed single-product retriever. Each crop follows the unchanged query encoder and exact-FAISS path over the same 4,580-product catalog, with no shelf-specific retrieval adaptation or re-embedding. The detector recovers 430 of 500 targets, giving $0.86$ recall.

\begin{table}[!t]
\centering
\caption{Shelf retrieval over 500 targets and 4,580 products. Conditional R@1 excludes detector misses; e2e denotes end-to-end retrieval.}
\label{tab:multiobject}
\scriptsize
\setlength{\tabcolsep}{1.6pt}
\resizebox{\columnwidth}{!}{%
\begin{tabular}{lccccc}
\toprule
Method & e2e R@1 & e2e R@5 & e2e R@10 & e2e MRR & Cond. R@1 \\
\midrule
Marqo-Ecommerce-L & \textbf{81.2} & \textbf{85.8} & \textbf{86.0} & \textbf{0.834} & \textbf{94.4} \\
Ours & 72.8 & 80.8 & 82.2 & 0.764 & 84.7 \\
OpenAI CLIP-L/14 & 72.2 & 83.2 & 84.2 & 0.769 & 84.0 \\
LoRA-adapted CLIP-B/16 & 69.4 & 81.0 & 83.2 & 0.744 & 80.7 \\
UniCom ViT-L/14 & 68.2 & 81.8 & 83.8 & 0.741 & 79.3 \\
DINOv3-L & 65.0 & 81.4 & 83.8 & 0.717 & 75.6 \\
\bottomrule
\end{tabular}}
\end{table}

End-to-end metrics retain all 500 targets and therefore include detection misses. Ours reaches $84.7\%$ conditional R@1 and $72.8\%$ end to end; specialized Marqo reaches $94.4\%$ conditional R@1.

\section{Public Catalog-Growth Check}
\label{supp:growth}

Products-10K provides the public-data counterpart to the main catalog-growth result. With both towers fixed, 500 evaluation identities are withheld and later appended without recomputing existing vectors.

\begin{table}[!ht]
\centering
\caption{Products-10K additive catalog growth.}
\label{tab:p10k-growth}
\scriptsize
\setlength{\tabcolsep}{3.0pt}
\begin{tabular}{lccc}
\toprule
Setting & R@1 $\uparrow$ & R@5 $\uparrow$ & R@10 $\uparrow$ \\
\midrule
Before adding 500 & \textbf{67.25} & 82.65 & 87.49 \\
After additive update & 66.75 & -- & -- \\
\bottomrule
\end{tabular}
\end{table}

R@1 changes by $0.50$ points after gallery growth. The supplied protocol does not establish identical before/after query populations, so this difference is not interpreted as an isolated effect of gallery growth. Only the new products are encoded.
\end{document}